\documentclass{article}

\usepackage{iclr2027_conference,times}
\iclrfinalcopy

\usepackage[utf8]{inputenc}
\usepackage[T1]{fontenc}
\usepackage{url}
\usepackage{booktabs}
\usepackage{amsmath,amssymb,amsthm}
\usepackage{amsfonts}
\usepackage{nicefrac}
\usepackage{microtype}
\usepackage{xcolor}
\usepackage{graphicx}
\usepackage{multirow}
\usepackage{array}
\usepackage{enumitem}
\usepackage{algorithm}
\usepackage{algpseudocode}
\usepackage{hyperref}

\definecolor{linkblue}{HTML}{0F4D92}
\hypersetup{
  colorlinks=true,
  linkcolor=linkblue,
  citecolor=linkblue,
  urlcolor=linkblue,
  pdftitle={When Can Local Planning Replace Search in World Models?},
  pdfauthor={Ashesh Kaji}
}

\newtheorem{proposition}{Proposition}

\title{When Can Local Planning Replace Search in World Models?}

\author{Ashesh Kaji\thanks{Code and result ledgers: \url{https://github.com/ashesh8500/local-planning-world-models}} \\
New York University \\
\texttt{ask9184@nyu.edu}
}

\begin{document}

\maketitle
\lhead{Preprint.}

\begin{abstract}
Test-time planning in latent world models currently relies on broad zero-order sampling (CEM) or backpropagated multiple shooting (PALM), both of which face steep latency or memory walls as predictors and visual latents scale. A natural expectation is that as world models become more accurate, lightweight forward-only local refinement should replace broad search. We test when this transition occurs by studying Ray-GN, a forward-only Gauss--Newton planner requiring zero backpropagation, across 2D manipulation (PushT), 2D navigation (Wall), and 3D manipulation (RoboJEPA). We find that the gap between local refinement and broad search is governed by \emph{local action-perturbation fidelity}---the smoothness and directional accuracy of predicted changes under small perturbations---rather than aggregate rollout error or global candidate ranking. At matched rollout error and higher global rank, rougher prediction errors degrade local refinement by over 20 percentage points without a detectable drop in CEM. On 3D RoboJEPA, an oracle ladder separates four failure modes: predictor roughness and frozen-encoder traps stall local steps on reaching until exact physics with physical distance narrows the search gap, whereas exact physics on pushing restores a zero-gradient non-contact plateau where pure local refinement fails to move the object and coarse seeding remains necessary. Across five architectures up to one million latent dimensions, serial Ray-GN avoids batched autodiff out-of-memory walls and ties our PALM reimplementation on single-basin PushT at $5$--$12\times$ lower wall-clock time, while broad sampling retains a clear advantage on multi-basin barriers and long-horizon crossings.
\end{abstract}

\section{Introduction}\label{sec:intro}

Test-time planning turns a learned latent world model into a zero-shot controller: given an initial observation and target embedding, an optimizer searches for actions whose predicted trajectory reaches the goal~\citep{lecun2022ami,zhou2025dinowm,assran2025vjepa2,zholus2026robojepa}. Because the task is specified only at inference, the planner directly sets both task competence and test-time compute.

Current benchmarks rely on two expensive planner families. Zero-order sampling such as the Cross-Entropy Method (CEM;~\citealp{rubinstein2004cem}) evaluates hundreds to thousands of rollouts per step, avoiding backpropagation while saturating throughput as predictors grow. Reverse-mode gradient planners---single-shooting (SS-Grad) and multiple-shooting augmented Lagrangians (PALM;~\citealp{bounou2026palm})---differentiate through the predictor, but store layer activations and, in multiple shooting, explicit latent slacks that grow to gigabytes as visual patch latents approach a million dimensions.

A common assumption is that these heavy planners are temporary scaffolding: as world models cut rollout error, lighter local optimization should take over. In practice, why forward-only local refinement fails remains confounded across four mechanisms: \emph{predictor unfaithfulness} (error magnitude versus local perturbation roughness), \emph{encoder cost distortion}~\citep{gonzalez2026limits,terver2026drives}, \emph{physical barriers and multi-basin non-convexity}~\citep{bounou2026palm}, and \emph{zero-gradient non-contact plateaus} on passive objects---compounded locally when nonlinear dynamics foreshorten Gauss--Newton steps.

\begin{figure}[t]
  \centering
  \includegraphics[width=0.98\textwidth]{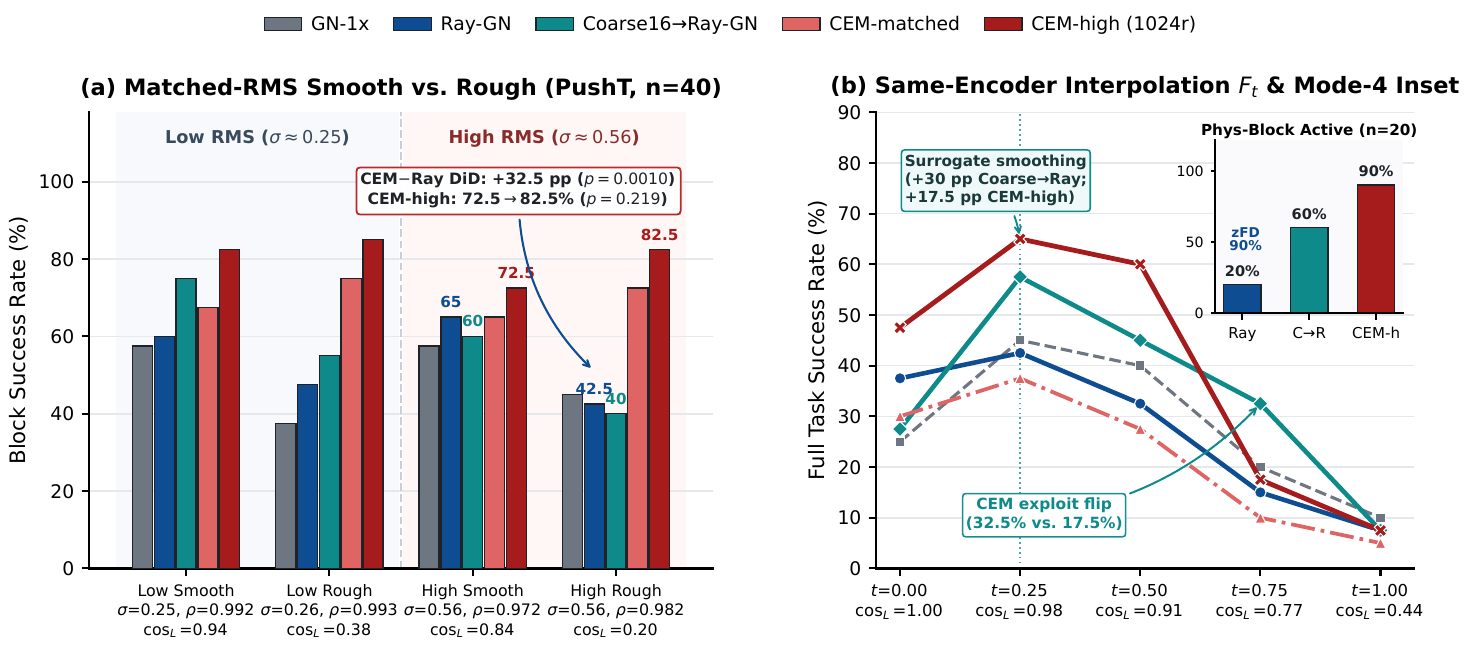}
  \vspace{-1.1em}
  \caption{\textbf{Controlled 2D fidelity phase diagram on PushT ($n{=}40$, zero random search for pure-local solvers).}
  \textbf{(a)} At matched 5-step RMS and \emph{higher} global Spearman rank, rougher error collapses local cosine and degrades Ray-GN by $22.5$ points without a detectable drop in CEM-high.
  \textbf{(b)} Same-encoder interpolation $F_t$ peaks at $t{=}0.25$ via surrogate basin smoothing for both local and sampling planners, before a CEM exploitation flip at $t{=}0.75$. Inset: under block-only exact physics, pure local Ray-GN hits $90\%$ zero-gradient steps; 16 coarse seeds establish contact.}
  \label{fig:e2_phase}
  \vspace{-0.5em}
\end{figure}

We ask a direct question: \emph{when can forward-only local refinement replace broad search, and which measurable property shifts that boundary?} Figure~\ref{fig:e2_phase} previews the answer. At matched rollout error and higher global rank, smooth errors leave local refinement intact while rough errors degrade it without a detectable drop in CEM. Yet exact dynamics alone do not remove every obstacle: exact physics restores sharp non-contact plateaus before an agent touches a passive object, keeping coarse seeding or broad search necessary whenever barriers or passive objects dominate. Our contributions are:
\begin{itemize}[leftmargin=1.35em,itemsep=0.5pt,topsep=1pt]
  \item \textbf{Local perturbation smoothness shifts the search gap beyond RMS and global rank.} We separate four failure modes through two exact local geometric identities and controlled 2D smooth-versus-rough and same-encoder experiments (\S\ref{sec:method}, \S\ref{sec:e2}).
  \item \textbf{3D interventional separation on RoboJEPA.} Through three-stratum replay and a full-rung oracle ladder on reaching and pushing, we separate predictor under-response from an encoder arm-return trap, showing where exact physics narrows the search gap versus where it restores a non-contact plateau (\S\ref{sec:e1}).
  \item \textbf{Hardware scaling and wall-clock frontier.} Across five architectures and fixed-model action dimensions, we map batched autodiff memory walls, linear forward-probe scaling, and where Ray-GN outperforms PALM and CEM versus where broad sampling retains a clear advantage (\S\ref{sec:e3}).
\end{itemize}

\section{Related Work}\label{sec:related}

\paragraph{World-model faithfulness and planning replay.}
Recent theory analyzes when predictive losses recover latent dynamics~\citep{klindt2026lejepa} or keep task-irrelevant variables~\citep{chen2026predictiveobjective}. Empirically, \citet{terver2026drives} ablate JEPA losses and planners, while \citet{gonzalez2026limits} define a \emph{faithful latent world model} via latent rollout consistency (LRC) under random-shooting MPC. Replay audits show rollout error poorly predicts planning: \citet{hu2026scale} bound regret via candidate ranking; \citet{zhang2026select} show wide search succeeds even when top-scored plans near chance; \citet{jia2026search} distinguish search failures from scoring failures on visual planners; \citet{lu2026das} cut ranking residuals via multi-checkpoint consensus (DAS); and LENS~\citep{anonymous2026lens} reweights sampling coordinates via \emph{action-response fidelity}. Rather than evaluating sampling under RMS or global rank, we isolate \emph{local action-perturbation fidelity} at matched RMS and rank, showing that the kind of predictive accuracy a planner needs depends on how it interrogates the model.

\paragraph{Representation geometry and action-sensitive objectives.}
Pixel world models prevent collapse via isotropic Gaussian regularization~\citep{maes2026lewm} or demand--supply balancing~\citep{sun2026sadl}, while \citet{ren2026content} study content--geometry tradeoffs. \citet{wang2026ts} straighten trajectories to narrow the GD--CEM gap, and \citet{moukheiber2026tempo} learn a temporal-step metric on frozen features. To keep action sensitivity, \citet{ivashkov2026smwm}, \citet{zhang2026deltajepa}, and \citet{strohm2026slim} add inverse-dynamics or latent-difference losses, \citet{won2026affect} match action-perturbation distributions (AFFECT), and \citet{sun2026intact} learn intent-to-action maps. We do not propose a training loss; we evaluate existing straightened and inverse-dynamics checkpoints alongside controlled perturbations and 3D oracle ladders.

\paragraph{Search, single-shooting, and multiple-shooting planners.}
DINO-WM~\citep{zhou2025dinowm}, V-JEPA~2~\citep{assran2025vjepa2}, and RoboJEPA~\citep{zholus2026robojepa} plan primarily with CEM~\citep{rubinstein2004cem,pinneri2021icem}, trading zero backprop for high rollout counts. Single-shooting gradient planners backpropagate sequentially through unrolled dynamics~\citep{zhou2025dinowm,wang2026ts,bounou2026palm}. Multiple-shooting and collocation relax dynamics with explicit states: LatCo~\citep{rybkin2021latco}, stochastic collocation GRASP~\citep{psenka2026grasp}, and augmented-Lagrangian PALM~\citep{bounou2026palm}, which leaves open fidelity sensitivity, latent scaling, and sampling starts. Closest on the solver side, LRTI~\citep{dai2026lrti} builds on bilinear control~\citep{pariente2026bwm} and runs one forward-only damped Gauss--Newton step ($\eta \le 1$) as tracking between searches. We instead study expanding-ray Gauss--Newton (Ray-GN) and Coarse$\to$Ray-GN as standalone planners against CEM and PALM.

\section{Framework and Method}\label{sec:method}

\subsection{Problem Setup and Four-Mode Failure Taxonomy}\label{sec:setup_taxonomy}

Given a frozen encoder $E_\phi:\mathcal{O}\to\mathbb{R}^{D_z}$, a $T$-step rollout $F:\mathcal{U}\to\mathbb{R}^{D_z}$ over bounded actions $u\in\mathcal{U}\subseteq\mathbb{R}^{D_u}$ ($D_u\le T d_a$), goal $z_g=E_\phi(o_g)$, and weight $W\in\mathbb{S}_{++}^{D_z}$, planning acts on \emph{three} surfaces:
\begin{equation}\label{eq:three_surfaces}
  C_{\mathrm{pred}}(u) := \|F(u)-z_g\|_W^2, \qquad
  C_{\mathrm{real}}(u) := \|F_{\mathrm{true}}(u)-z_g\|_W^2, \qquad
  D(u),
\end{equation}
where $F_{\mathrm{true}}(u):=E_\phi(o_T(u))$ encodes the realized environment outcome and $D(u)\ge 0$ is physical task error (kept strictly distinct from $C_{\mathrm{real}}$). Planning fails for fundamentally different reasons depending on whether the discrepancy lies between the predictor and encoder ($C_{\mathrm{pred}}$ vs.\ $C_{\mathrm{real}}$), between the encoder and the physical objective ($C_{\mathrm{real}}$ vs.\ $D$), or in the geometry of $D$ itself. We refer to local directional and Jacobian agreement between $F$ and $F_{\mathrm{true}}$ under small perturbations as \emph{local action-perturbation fidelity}, reserving ``action-response fidelity'' for sampling-metric reweighting (LENS;~\citealp{anonymous2026lens}) and ``faithful latent world model'' / $\mathrm{LRC}$ for~\citet{gonzalez2026limits}.

On any fixed bank $\mathcal{U}_{\mathrm{bank}}$ with minimizers $u_F,u_E,u_*$ of $C_{\mathrm{pred}},C_{\mathrm{real}},D$, regret telescopes as
\begin{equation}\label{eq:regret_split}
  D(u_S) - D(u_*)
  = \underbrace{\big[D(u_S) - D(u_F)\big]}_{\text{optimization gap}}
  + \underbrace{\big[D(u_F) - D(u_E)\big]}_{\text{predictor error}}
  + \underbrace{\big[D(u_E) - D(u_*)\big]}_{\text{encoder distortion}\;\ge\,0},
\end{equation}
where the first two differences are signed, so bank Top-1 ratios are descriptive attributions rather than nonnegative causal shares. Evaluating local and broad planners along the oracle ladder ($F{\to}F_{\mathrm{true}}{\to}D$) separates \textbf{four failure modes}:
\begin{enumerate}[leftmargin=1.35em,itemsep=0.5pt,topsep=1.5pt]
  \item \textbf{Predictor unfaithfulness:} $F$ mispredicts global bias $b(u):=F(u)-F_{\mathrm{true}}(u)$ or local perturbation response $e:=[F(u{+}\delta u)-F(u)]-[F_{\mathrm{true}}(u{+}\delta u)-F_{\mathrm{true}}(u)]$; higher local fidelity narrows the search gap.
  \item \textbf{Encoder cost distortion:} $C_{\mathrm{real}}$ misranks physical states ($D(u_E)>D(u_*)$) or forms rugged visual traps under exact physics (e.g., wrist-camera occlusion or arm-return goal images).
  \item \textbf{Physical barriers and non-convexity:} Obstacles, doorways, or finite-horizon detours create multiple basins on $D$, trapping single-start local refinement regardless of model accuracy.
  \item \textbf{Physical zero-gradient non-contact plateaus:} Before touching a passive object, small perturbations leave it stationary ($\nabla_u F_{\mathrm{oracle,obj}}\equiv 0$). Better models \emph{restore} this plateau, so pure local search stalls while coarse or broad search remains needed to establish contact.
\end{enumerate}

\subsection{Why Local Steps Foreshorten, Reverse, or Scale Differently}\label{sec:foreshortening_autopsy}

\paragraph{Projected Gauss--Newton step-length scaling.}
In $W^{1/2}$-whitened coordinates ($\|\cdot\|_W=\|\cdot\|_2$) at $u=0$, assume $F$ is piecewise-$C^1$ along $\{tu^*:t\in[0,1]\}$ and differentiable at $0$ with full-column-rank Jacobian $J_0:=J_F(0)$ ($G_0:=J_0^\top J_0\succ 0$), and let $u^*\in\mathcal{U}\setminus\{0\}$ satisfy $z_g=F(u^*)+r_\perp$ ($r_\perp\perp\operatorname{col}(J_0)$). Along $\gamma_{\mathrm{act}}(t):=F(tu^*)$ ($t\in[0,1]$), set $c_{\mathrm{ray}}:=\|F(u^*)-F(0)\|_2>0$, $v_0:=\|J_0 u^*\|_2=\|u^*\|_{G_0}>0$, $\bar{v}_{\mathrm{act}}:=\int_0^1\|\gamma'_{\mathrm{act}}(t)\|_2\,dt$, tortuosity $\tau_{\mathrm{act}}:=\bar{v}_{\mathrm{act}}/c_{\mathrm{ray}}\ge 1$, and $\psi_{\mathcal{T}_0}:=\angle(F(u^*)-F(0),\operatorname{col}(J_0))$.

\begin{proposition}[Projected Gauss--Newton step-length identity]\label{prop:foreshorten}
The undamped Gauss--Newton step $d_{\mathrm{GN}}:=J_0^\dagger(z_g-F(0))$ obeys
\begin{equation}\label{eq:foreshorten}
  \|d_{\mathrm{GN}}\|_{G_0} = c_{\mathrm{ray}}\cos\psi_{\mathcal{T}_0}, \qquad
  \frac{\|d_{\mathrm{GN}}\|_{G_0}}{\|u^*\|_{G_0}}
  = \frac{c_{\mathrm{ray}}}{v_0}\cos\psi_{\mathcal{T}_0}
  = \left(\frac{\bar{v}_{\mathrm{act}}}{v_0}\right)\frac{\cos\psi_{\mathcal{T}_0}}{\tau_{\mathrm{act}}}.
\end{equation}
\end{proposition}

\noindent\textit{Intuition.} In plain terms, $c_{\mathrm{ray}}/v_0$ can be $<1$ (foreshortening) or $>1$ (overshoot): even when the local Jacobian points straight toward the goal, decelerating dynamics shrink the Gauss--Newton step well below the true displacement. On the 1D speed-compression map $F_\kappa(x)=x/(1+\kappa x)$ ($\kappa>0$) targeting $z_g=F_\kappa(1)=(1+\kappa)^{-1}$ from $x=0$, $F_\kappa'(0)=1$ and $\cos\psi_{\mathcal{T}_0}=1$: direction $+1$ is exact, yet $d_{\mathrm{GN}}=(1+\kappa)^{-1}$ foreshortens $8\times$ at $\kappa=7$ via speed deceleration (not path bending). Contracting line searches ($\alpha\le 1$;~\citealp{dai2026lrti}) only shrink this step further, whereas one parallel expanding ray batch $\alpha\in\{\tfrac{1}{4},1,2,4,8,16\}$ recovers $\alpha^*=1+\kappa$. Since $\bar{v}_{\mathrm{act}}/\tau_{\mathrm{act}}\equiv c_{\mathrm{ray}}$, $c_{\mathrm{ray}}/v_0$ isolates endpoint scaling.

\paragraph{Signed finite-step margin decomposition.}
For any step $\delta u$, set $r:=F(u)-z_g$, $b:=F(u)-F_{\mathrm{true}}(u)$, $p:=F(u{+}\delta u)-F(u)$, $q:=F_{\mathrm{true}}(u{+}\delta u)-F_{\mathrm{true}}(u)$, and $e:=p-q$, so $b(u{+}\delta u)=b(u)+e$.

\begin{proposition}[Signed finite-step margin decomposition]\label{prop:autopsy}
When $R:=\|r\|_W>0$ and $p,q\neq 0$, let $x:=\|p\|_W/R$, $g:=\|q\|_W/\|p\|_W$, $m:=\langle p,-r\rangle_W/(\|p\|_W R)$, $h:=\langle q,-r\rangle_W/(\|q\|_W R)$, $j:=\langle q,b\rangle_W/(\|q\|_W R)$, $M_{\mathrm{pred}}:=m-\tfrac{x}{2}$, and $M_{\mathrm{real}}:=h+j-\tfrac{gx}{2}$. With zero Taylor remainder,
\begin{equation}\label{eq:autopsy}
  \frac{\Delta C_{\mathrm{pred}}}{R^2}{=}-2x M_{\mathrm{pred}},\;\;
  \frac{\Delta C_{\mathrm{real}}}{R^2}{=}-2gx M_{\mathrm{real}},\;\;
  M_{\mathrm{real}} = M_{\mathrm{pred}}
    + \underbrace{(h{-}m)}_{\text{direction}}
    + \underbrace{\tfrac{1-g}{2}x}_{\text{gain}}
    + \underbrace{j}_{\text{anchor}}.
\end{equation}
Thus optimization reverses ($\Delta C_{\mathrm{pred}}<0<\Delta C_{\mathrm{real}}$) if and only if $M_{\mathrm{pred}}>0>M_{\mathrm{real}}$.
\end{proposition}

In plain terms, a step that looks helpful to the predictor ($M_{\mathrm{pred}}>0$) still hurts in reality ($M_{\mathrm{real}}<0$) whenever the true response points off-axis ($h<m$) or moves far more than predicted ($g\gg 1$, i.e., predictor under-response). Equation~\eqref{eq:autopsy} is exact for fixed-$W$ quadratic costs across CEM, PALM, SS-Grad, Ray-GN, and nonsmooth contacts (Appendix~\ref{app:proofs}), and serves as a frozen-weight $L_2$ diagnostic surrogate when an optimizer minimizes $L_1$ via IRLS; we co-report resolution rates ($p,q\neq 0$) and $g$ because $\Delta C_{\mathrm{real}}\to 0$ as $g\to 0$.

\paragraph{Error smoothness versus magnitude.}
For a zero-mean error field $b(u)$ with RMS $\sigma$ and correlation length $\ell$, local perturbation RMS scales as $(\mathbb{E}[\|e\|^2])^{1/2}\sim\sigma\|\delta u\|/\ell$ for $\ell\gg\|\delta u\|$, canceling in finite differences ($e\approx 0$) and preserving local accuracy at moderate $\sigma$. For rough error ($\ell\lesssim\|\delta u\|$), $(\mathbb{E}[\|e\|^2])^{1/2}=O(\sigma)$ (specifically $\approx\sqrt{2}\sigma$ under decorrelated endpoints; Appendix~\ref{app:proofs}), widening the search gap at matched RMS and matched or higher global rank correlation. Same-encoder interpolation $F_t(u):=F_{\mathrm{true}}(u)+t[F(u)-F_{\mathrm{true}}(u)]$ ($t\in[0,1]$) scales $(b_t,e_t)$ linearly without cross-encoder distortion; small $t>0$ also acts as \emph{surrogate basin smoothing} across sharp cliffs, helping both local and sampling search before large $t$ breaks global ranking.

\begin{table}[t]
\centering
\caption{Per-iteration complexity across $B_{\mathrm{ep}}$ episodes ($1$ online MPC; $50$ batched~\citep{bounou2026palm}): SS-Grad/PALM batch $B_{\mathrm{ep}}$ episodes jointly, whereas CEM/Ray-GN run episodes serially (1-at-a-time) to keep activation VRAM (excl.\ weights) $B_{\mathrm{ep}}$-invariant (calls per episode; total scales by $B_{\mathrm{ep}}$). Dims $(D_z,D_u)$, horizon $T$, depth $L$, tokens $N_{\mathrm{tok}}$, chunk $B_c$, FD probes $S_{\mathrm{FD}}{\in}\{D_u,2D_u\}$, rays $R{\le}9$, $B_{\mathrm{rg}}{:=}\min(B_c,\max(S_{\mathrm{FD}},R))$, $M_{\mathrm{act}}$ 1-step backprop VRAM ($O(LD_z{+}LN_{\mathrm{tok}}^2)$ in ViTs), $M_{\mathrm{inf}}$ depth-$L$-invariant \texttt{no\_grad()} scratch.}
\label{tab:complexity}
\vspace{1pt}
\scriptsize
\setlength{\tabcolsep}{2.0pt}
\renewcommand{\arraystretch}{1.06}
\begin{tabular}{@{}llllll@{}}
\toprule
\textbf{Planner} & \textbf{AD} & \textbf{Opt.\ State} & \textbf{Peak Act.\ VRAM} & \textbf{Calls/ep / Depth} & \textbf{Lin.\ Alg.\ \& Tradeoff} \\
\midrule
CEM & None & $O(D_u)$ & $O\big(B_c(M_{\mathrm{inf}}{+}TD_z^\dagger)\big)$ & $N_{\mathrm{pop}}T$ fwd / $\lceil\tfrac{N_{\mathrm{pop}}}{B_c}\rceil T$ & $O(N_{\mathrm{pop}}D_u)$; $N_{\mathrm{pop}}$ time \\
SS-Grad & BPTT & $O(B_{\mathrm{ep}}D_u)$ & $O(B_{\mathrm{ep}}T M_{\mathrm{act}})^*$ & $O(1)$ bwd / $2T$ & $O(D_u)$; $T{\cdot}L$ VRAM \\
PALM & 1-step & $O(B_{\mathrm{ep}}(TD_z{+}D_u))$ & $O\big(B_{\mathrm{ep}}T(M_{\mathrm{act}}{+}D_z)\big)^{**}$ & $O(1)$ par.\ bwd / $O(1)$ & $O(TD_z)$; $4(T{-}1)D_z$ state \\
Ray-GN & None & $O(D_u)$ & $O\big(B_{\mathrm{rg}}(M_{\mathrm{inf}}{+}TD_z^\dagger){+}S_{\mathrm{FD}}D_z\big)$ & $(S_{\mathrm{FD}}{+}R)T$ / $K_{\mathrm{rg}}T^\ddagger$ & $O(D_zD_u^2{+}D_u^3)$; $O(D_u)$ \\
\bottomrule
\end{tabular}
\vspace{1pt}
\begin{flushleft}
\scriptsize
$^*$Checkpointing lowers SS-Grad VRAM to $O(B_{\mathrm{ep}}(TD_z{+}M_{\mathrm{act}}))$ at $+T$ fwd recompute.
$^{**}$Serializing PALM's $T$ steps lowers activation VRAM to $O(B_{\mathrm{ep}}(M_{\mathrm{act}}{+}TD_z))$ at depth $2T$, retaining $4(T{-}1)D_z$ primal/dual/Adam floats/ep. AD takes $O(1)$ backward passes in $D_u$ (not $O(1)$ input-layer FLOPs).
$^\ddagger$$K_{\mathrm{rg}}{:=}\lceil S_{\mathrm{FD}}/B_c\rceil{+}\lceil R/B_c\rceil$ ($=2$ when $B_c{\ge}\max(S_{\mathrm{FD}},R)$).
$^\dagger$KV-cache for causal transformers; Coarse($M$)$\to$Ray-GN adds one $MT$-call init batch.
\end{flushleft}
\vspace{-8pt}
\end{table}

\paragraph{Memory and compute scaling.}
Table~\ref{tab:complexity} contrasts the four planner families. Autodiff planners (SS-Grad, PALM;~\citealp{bounou2026palm}) take $O(1)$ backward passes in $D_u$ (flat step time in $D_u$), but store $L$-layer activations (plus $4(T{-}1)D_z$ primal/dual/Adam floats per episode in PALM) scaling with $B_{\mathrm{ep}}$ and $N_{\mathrm{tok}}^2$ when episodes are batched jointly (microbatching AD across episodes similarly bounds activation VRAM at lower throughput). Forward-only Ray-GN runs episodes serially and keeps VRAM independent of $L$ and $B_{\mathrm{ep}}$ via chunking, at the cost of $S_{\mathrm{FD}}\in\{D_u,2D_u\}$ forward probes and $O(D_zD_u^2{+}D_u^3)$ normal equations, so latency grows linearly in $D_u$ and with model size.

\subsection{Forward-Only Ray-GN and Coarse-to-Local Planning}\label{sec:raygn_method}

Algorithm~\ref{alg:raygn} defines our forward-only optimizer (concrete hyperparameters in Appendix~\ref{app:ledgers}). Setting $M{=}0$ gives pure-local Ray-GN from $u=\Pi_{\mathcal{U}}(0)$ with zero random search, and $\mathcal{A}=\{1\}$ recovers GN-1x. Setting $M>0$ ($M\in\{16,32\}$) gives Coarse($M$)$\to$Ray-GN, using one parallel batch of $M$ proposals to cross Mode~3 barriers or Mode~4 plateaus before refinement (Coarse-only sets $K{=}0$). All rollouts run under \texttt{no\_grad()}, using Charbonnier IRLS weights $w_i=(r_i^2{+}\delta^2)^{-1/2}$ ($\delta{=}\max(0.1\,\mathrm{med}(|r|),10^{-8})$) for $L_1$ costs.

\begin{algorithm}[!tb]
\caption{Forward-Only Ray-GN ($M{=}0$) and Coarse($M$)$\to$Ray-GN ($M{>}0$)}\label{alg:raygn}
\scriptsize
\begin{algorithmic}[1]
\Require $F$, goal $z_g$, box $\mathcal{U}=[\ell,h]\subset\mathbb{R}^{D_u}$, FD radius $s$, rays $\mathcal{A}=\{0.25,1,2,4,8,16\}$, damping e.g.\ $\mathcal{M}=\{0.25,1,4\}$, $M\ge 0$, iters $K$.
\State $u_0\gets\Pi_{\mathcal{U}}(0)$; if $M{>}0$, eval $\{u_0,u^{(1)},\dots,u^{(M)}\}\subset\mathcal{U}$ in one \texttt{no\_grad()} batch and set $u\gets\arg\min C_{\mathrm{pred}}$; else $u\gets u_0$.
\For{$k = 1,\dots,K$}
  \State Eval bounded FD stencil $U_{\mathrm{FD}}(u,s)$ ($2D_u$ central or $D_u$ fwd) in one batch $\to$ $J\in\mathbb{R}^{D_z\times D_u}$ and best probe $(u_{\mathrm{st}},C_{\mathrm{st}})$.
  \State Form $H=J^\top W J$, $g=J^\top W(F(u)-z_g)$ (IRLS for $L_1$); set $\lambda\gets 10^{-2}\operatorname{tr}(H)/D_u$ on $k{=}1$.
  \State \textbf{if} $\|g\|_2\le 10^{-8}$ \textbf{then} (\textbf{if} $C_{\mathrm{st}}<C_{\mathrm{pred}}(u)$ \textbf{then} $u\gets u_{\mathrm{st}}$; \textbf{continue}; \textbf{else} \textbf{break}).
  \State Solve $(H{+}m\lambda I)d_{m\lambda}{=}{-}g$ (box-constrained active set) for $m{\in}\mathcal{M}$; $\mathcal{C}{=}\{\Pi_{\mathcal{U}}(u{+}\alpha d_\lambda)\}_{\alpha\in\mathcal{A}}\cup\{\Pi_{\mathcal{U}}(u{+}d_{m\lambda})\}_{m\in\mathcal{M}\setminus\{1\}}$.
  \State Eval $F(\mathcal{C})$ in one \texttt{no\_grad()} batch; pick $u_{\mathrm{best}}=\arg\min_{v\in\mathcal{C}} C_{\mathrm{pred}}(v)$ with winning $(\alpha_*, m_*)$.
  \State \textbf{if} $C_{\mathrm{pred}}(u_{\mathrm{best}})<C_{\mathrm{pred}}(u)$ \textbf{then} $u\gets u_{\mathrm{best}}$; $\lambda\gets\lambda\cdot(0.5\text{ if }\alpha_*{>}1,\ 2\text{ if }\alpha_*{<}1,\ m_*\text{ else})$.
  \State \textbf{else if} retries $<1$ \textbf{then} $\lambda\gets\min(32\lambda,\lambda_{\max})$ and repeat Step~6;
  \State \textbf{else if} $C_{\mathrm{st}}<C_{\mathrm{pred}}(u)$ \textbf{then} $u\gets u_{\mathrm{st}}$; \textbf{else} \textbf{break}. \Comment{saddle / boundary guard}
\EndFor
\State \Return $u$.
\end{algorithmic}
\end{algorithm}

\section{Experiments}\label{sec:exp}

We evaluate three axes: controlled 2D fidelity perturbations on PushT (\S\ref{sec:e2}), 3D physical grounding on RoboJEPA 300M (\S\ref{sec:e1}), and an empirical \texttt{fp32} hardware survey and wall-clock frontier against PALM, SS-Grad, and CEM (\S\ref{sec:e3}). Fairness controls and ray-sweep causal isolations on 3D RoboJEPA appear in Appendix~\ref{app:e4}; corroboration across $22\text{M}$--$8\text{B}$ predictors and training regularizers appears in Appendix~\ref{app:corroboration}.

\paragraph{Experimental protocol.}
Every local-versus-sampling comparison (\S\ref{sec:e2}, \S\ref{sec:e1}, and Ray-GN vs.\ CEM in \S\ref{sec:e3}) matches action parameterization, horizon, and bounds on held-out episodes with zero training overlap and zero repeat-action drift; in Table~\ref{tab:e3b}, PALM and SS-Grad optimize in full action space ($50\text{D}/100\text{D}$), while Appendix~\ref{app:ledgers} also reports subspace-matched PALM controls. Pure-local GN-1x and Ray-GN start from zero with zero random search. To separate coarse seeding from iterative search, we evaluate Coarse($M$) alone, Coarse($M$)$\to$Ray-GN, and CEM-matched, whose fixed rollout budget matches Coarse($M$)$\to$Ray-GN within $3\%$ on 3D RoboJEPA (\S\ref{sec:e1}) and the hardware frontier (\S\ref{sec:e3}) and sits slightly above it on controlled PushT (\S\ref{sec:e2}) due to early stopping. Because large augmented-Lagrangian weights overflow half precision on Turing GPUs, all hardware and frontier runs (\S\ref{sec:e3}) use \texttt{fp32} with zero instabilities. Lacking an official PALM release, we reimplement Algorithm~1 of \citet{bounou2026palm} using native checkpoint history and separated-proprioception repacking (rollout parity $\le 3.8{\times}10^{-6}$), labeled PALM (reimpl.); Wall episodes are verified crossings from random trajectories rather than shortest-path expert episodes, so absolute PALM rates differ from \citet{bounou2026palm}. All paired tests, confidence intervals, and full ledgers appear in Appendix~\ref{app:ledgers}.

\subsection{Controlled 2D Fidelity Mechanism on PushT}\label{sec:e2}

We test 40 held-out PushT episodes---evenly split between active block-pushing and stationary-block configurations, plus a 20D linear-ramp check---under one fixed visual encoder $E_\phi$.

\paragraph{At matched rollout error and higher global rank, rougher error degrades local refinement and reverses the preferred planner.}
We add an independent episode-specific deterministic Fourier error field per episode and frequency (40 distinct fields per condition; Appendix~\ref{app:ledgers}) to $F_{\mathrm{oracle}}$, calibrated to matched 5-step RMS at low and high amplitudes and crossed with smooth versus rough frequencies. At high RMS ($\sigma{\approx}0.56$; Figure~\ref{fig:e2_phase}a), the rough field achieves \emph{higher} global ranking ($\rho_G{=}0.982$ vs.\ $0.972$), yet fractures local geometry: local cosine drops from $0.84$ to $0.20$, local reversals jump nearly fivefold, and Jacobian error grows tenfold. This roughness drops Ray-GN by $22.5$ points in both block and full success while leaving no detectable drop in CEM-high ($72.5\%$ to $82.5\%$), widening the search-gap interaction by $32.5$ points in block success and $11.3$ pixels in block error, with GN-1x and Coarse16$\to$Ray-GN showing the same pattern.

The low-error regime ($\sigma{\approx}0.25$) makes the practical consequence even sharper: with near-perfect global ranking ($\rho_G{=}0.992$ vs.\ $0.993$), dropping local directional agreement from $0.94$ to $0.38$ reverses which planner wins at approximately the same budget, flipping Coarse16$\to$Ray-GN from beating budget-matched CEM ($50\%$ vs.\ $35\%$ full success) to losing ($20\%$ vs.\ $40\%$). The same pattern persists in 20 dimensions.

\paragraph{Same-encoder interpolation, visual-versus-physical oracles, and Mode~4.}
Blending the physics oracle with a learned predictor inside one fixed encoder, $F_t(u){=}(1{-}t)F_{\mathrm{oracle}}(u){+}t F_{\mathrm{learned}}(u)$ (Figure~\ref{fig:e2_phase}b), yields a non-monotonic peak at $t{=}0.25$: \emph{both} Coarse16$\to$Ray-GN ($+30$ points) and CEM-high ($+17.5$ points) improve as zero-gradient steps vanish. Because CEM uses no finite differences, this reflects \emph{surrogate basin smoothing} across contact cliffs rather than dead-probe escape alone. By $t{=}0.75$, decaying global rank triggers optimizer exploitation~\citep{smith2006optimizer}, dropping CEM-high below Coarse16$\to$Ray-GN ($17.5\%$ vs.\ $32.5\%$).

Replacing the frozen visual cost $C_{\mathrm{real}}$ at $t{=}0$ ($27.5\%$ and $47.5\%$ full success) with physical-state cost $D_{\mathrm{full}}$ lifts success by $35$ points: Coarse16$\to$Ray-GN reaches $62.5\%$ ahead of budget-matched CEM ($42.5\%$), while pure Ray-GN still trails CEM-high. Under block-only exact physics (Figure~\ref{fig:e2_phase}b inset), pure Ray-GN hits $90\%$ zero-gradient steps ($20\%$ active success), directly exhibiting Mode~4; 16 coarse proposals establish contact ($60\%$), and CEM-high reaches $90\%$.

\subsection{3D Physical Grounding on RoboJEPA 300M (\texorpdfstring{$H{=}5$}{H=5})}\label{sec:e1}

\begin{figure}[t]
  \centering
  \includegraphics[width=0.98\textwidth]{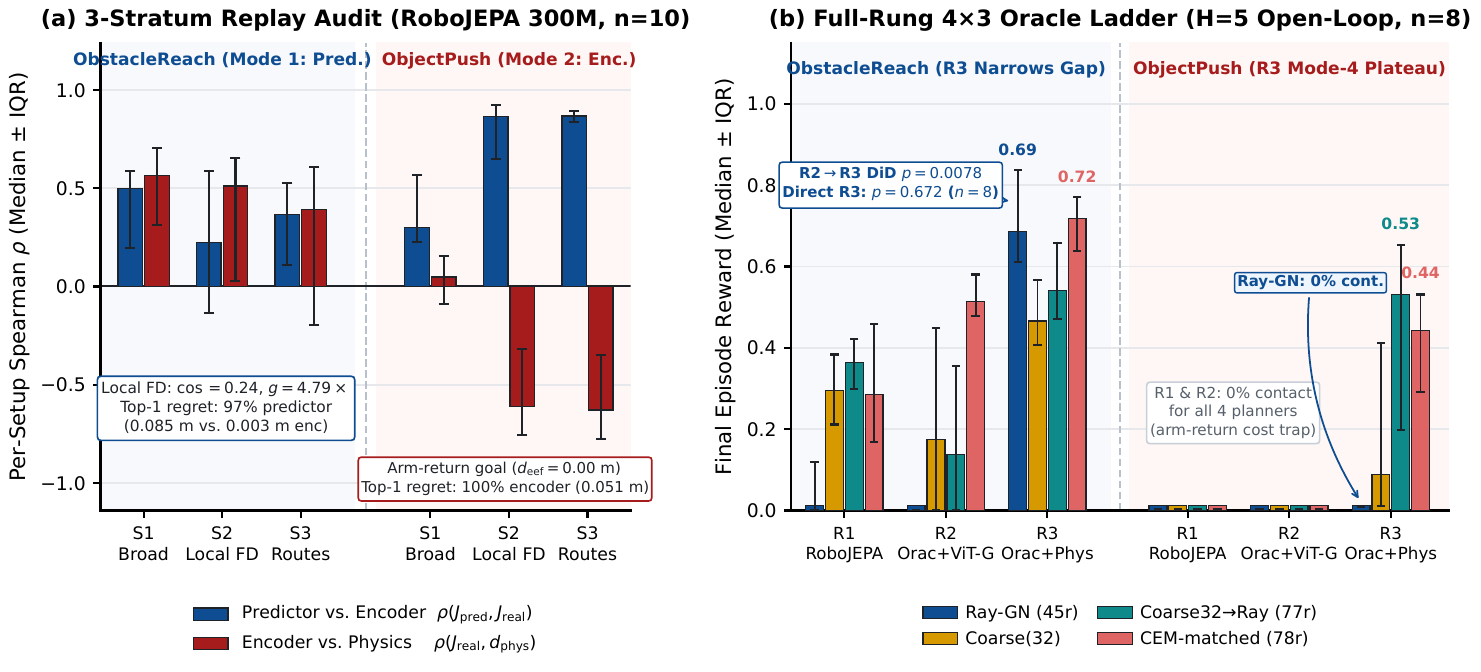}
  \vspace{-1.1em}
  \caption{\textbf{3D physical grounding on RoboJEPA 300M ($H{=}5$, $15\text{D}$ actions).}
  \textbf{(a)} Three-stratum replay ($n{=}10$/task): ObstacleReach preserves moderate broad rank while local FD collapses under $4.79\times$ predictor under-response; ObjectPush tracks the encoder closely while both anti-correlate with physical pushing because every goal image returns the arm home.
  \textbf{(b)} Full-rung $4{\times}3$ open-loop oracle ladder ($n{=}8$/task): exact physics with physical distance (R3) narrows the ObstacleReach search gap, whereas ObjectPush R3 exposes a Mode-4 plateau where pure local Ray-GN never moves the object beyond $5$\,mm.}
  \label{fig:e1_3d}
  \vspace{-0.5em}
\end{figure}

We next audit RoboJEPA 300M~\citep{zholus2026robojepa}, a million-dimensional frozen ViT-G world model, on multi-kitchen 3D reaching (ObstacleReach) and pushing (ObjectPush) over a five-step horizon.

\paragraph{Three-stratum replay separates predictor under-response from encoder distortion.}
Replaying candidates drawn from broad sampling, local finite-difference neighborhoods, and scripted routes ($1{,}440$ total rollouts; Figure~\ref{fig:e1_3d}a) shows that the two tasks fail through opposite channels. On \textbf{ObstacleReach (Mode~1)}, broad candidate ranking is moderate, yet local perturbations fail sharply: local cosine drops to $0.24$ and more than half of local probes reverse sign in realized cost. Applying the signed margin decomposition (Proposition~\ref{prop:autopsy}; Appendix~\ref{app:ledgers}) traces these reversals primarily to predictor under-response: realized displacements are nearly five times larger than predicted ($g{=}4.79\times$), turning positive predicted margins negative and leaving nearly all Top-1 bank regret to predictor error.

\textbf{ObjectPush (Mode~2)} exhibits the mirror image. Every canonical goal image records the robot arm back at its home position after pushing the object, so arm motion dominates the visual patches. Across all ten setups, even with zero predictor error, scoring the 72 realized outcomes with the frozen encoder selects the \emph{zero-command plan} every single time, despite the same candidate bank containing actions that move the object a median $5.1$\,cm closer to its target. The predictor tracks the encoder faithfully while both anti-correlate with physical pushing ($\rho{\approx}{-}0.66$), attributing $100\%$ of bank Top-1 regret to encoder distortion.

\paragraph{An oracle ladder tests Modes 1, 2, and 4 interventionally.}
We evaluate all four planners in single-shot open-loop planning across three rungs: the learned model (R1), exact physics scored by the frozen ViT-G encoder (R2), and exact physics scored by 3D physical distance (R3; Figure~\ref{fig:e1_3d}b, full 24-cell ledger in Table~\ref{tab:e1b_full}). On ObstacleReach, removing predictor error alone (R1 to R2) lifts CEM-matched substantially while leaving both pure Ray-GN and Coarse32$\to$Ray-GN stalled, showing that the frozen ViT-G surface itself forms rugged local basins. Replacing ViT-G with physical distance (R3) removes that trap: pure local Ray-GN improves on every episode and narrows the mean Ray-GN--CEM error gap from $+0.23$\,m at R2 to $-0.02$\,m at R3 in roughly half as many rollouts (the remaining direct difference at R3 is small and inconclusive at $n{=}8$; Appendix~\ref{app:ledgers}). Coarse seeding helps less at R3 because roughly a third of coarse-seeded probes hit obstacle boundaries.

On ObjectPush---where we track object interaction via object displacement exceeding $5$\,mm---the arm-return visual trap keeps all four planners from moving the object beyond $5$\,mm at R1 and R2. Moving to R3 removes the visual trap but exposes Mode~4: pure local Ray-GN still moves the object beyond $5$\,mm in $0/8$ episodes, because local perturbations around rest leave a passive object motionless. Thirty-two coarse proposals displace the object in $6/8$ episodes, and local refinement then improves final distance on \emph{every one of those six} (cutting median error from $0.107$\,m to $0.058$\,m), outperforming Coarse-only and pure Ray-GN while remaining comparable to budget-matched CEM.

\subsection{Empirical Hardware Survey, \texorpdfstring{$D_u$}{Du} Scaling, and PALM Frontier}\label{sec:e3}

\begin{figure}[t]
  \centering
  \includegraphics[width=0.98\textwidth]{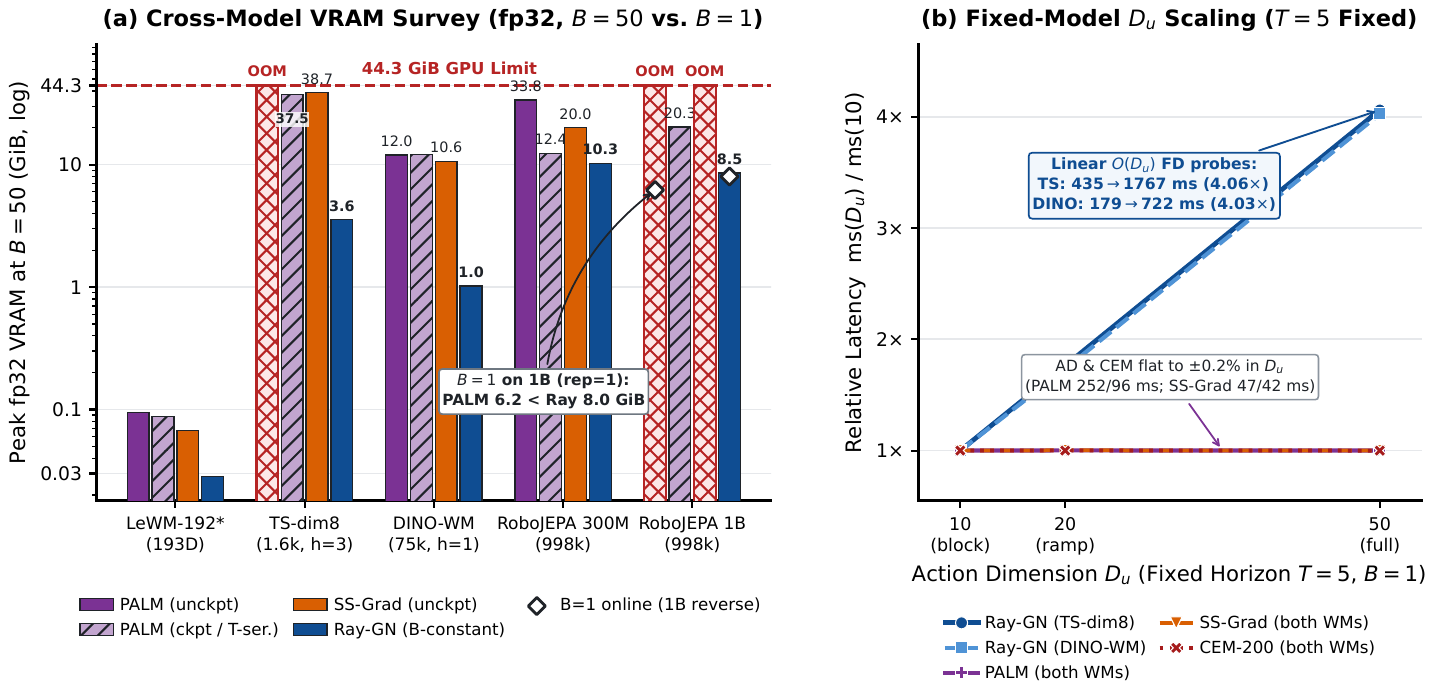}
  \vspace{-1.1em}
  \caption{\textbf{Empirical \texttt{fp32} hardware survey and fixed-model $D_u$ scaling (Quadro RTX 8000, $44.3$\,GiB usable).}
  \textbf{(a)} Peak VRAM at $B{=}50$ across five architectures from synthetic LeWM-192* to RoboJEPA 1B. Uncheckpointed jointly batched PALM runs out of memory on TS-dim8 (three-frame history) and RoboJEPA 1B, where SS-Grad also OOMs; serial Ray-GN stays constant in $B$. Diamonds mark the online $B{=}1$ reversal on 1B.
  \textbf{(b)} At fixed horizon $T{=}5$ across block-constant, linear-ramp, and full parameterizations, Ray-GN latency scales linearly in $D_u$ while AD and CEM remain flat.}
  \label{fig:e3a_hw}
  \vspace{-0.5em}
\end{figure}

\paragraph{Autodiff memory walls versus linear probe scaling.}
Figure~\ref{fig:e3a_hw}a profiles peak \texttt{fp32} VRAM across five architectures from synthetic LeWM-192 to the million-dimensional RoboJEPA 1B. Under jointly batched execution ($B{=}50$;~\citealp{bounou2026palm}), uncheckpointed PALM runs out of memory on TS-dim8---whose three-frame history inflates attention activations past single-frame DINO-WM---and on RoboJEPA 1B, where uncheckpointed SS-Grad also OOMs even at a conservative single-repeat bound. Checkpointing or step serialization restores execution at high memory and runtime cost, whereas serial Ray-GN stays constant in batch size (microbatching autodiff across episodes similarly caps activation memory at lower throughput while retaining per-episode primal and dual state). Two reverse axes bound this advantage: in online $B{=}1$ control on 1B, PALM uses less memory than Ray-GN's chunked KV cache ($6.2$ vs.\ $8.0$\,GiB); and holding the model and horizon fixed while expanding actions from 10 to 50 dimensions (Figure~\ref{fig:e3a_hw}b), autodiff and CEM stay flat while Ray-GN scales linearly ($4\times$) via its $O(D_u)$ probes.

\begin{figure}[t]
  \centering
  \includegraphics[width=0.98\textwidth]{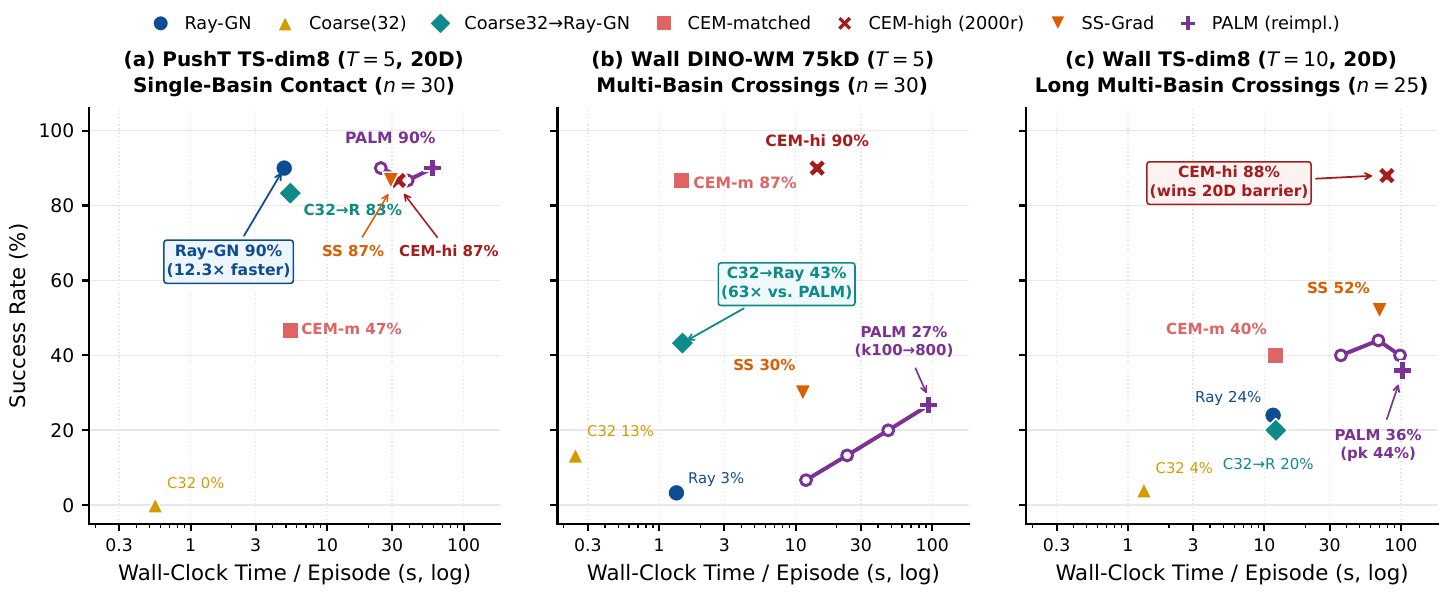}
  \vspace{-1.1em}
  \caption{\textbf{Success rate versus wall-clock time per episode (\texttt{fp32}, RTX 8000; open circles show PALM iteration curves).}
  \textbf{(a)} Single-basin PushT: Ray-GN ties PALM at $90\%$ in $5$--$12\times$ less time and beats budget-matched CEM by over 40 points.
  \textbf{(b)} High-dimensional DINO-WM Wall crossings: CEM-matched dominates at equal time and VRAM, while Coarse32$\to$Ray-GN runs over $60\times$ faster than unconverged PALM.
  \textbf{(c)} Long-horizon $20\text{D}$ Wall crossings: broad sampling and SS-Grad retain a clear advantage over local refinement and PALM.}
  \label{fig:e3b_frontier}
  \vspace{-0.5em}
\end{figure}

\begin{table}[t]
\centering
\caption{\textbf{Full \texttt{fp32} accuracy, wall-clock time (s), and peak VRAM (GiB) across four benchmarks.} Wall episodes are verified crossings; PALM/SS-Grad use full action space ($50\text{D}/100\text{D}$), while Ray-GN/CEM use compact subspaces (subspace-matched PALM and McNemar tests in Appendix~\ref{app:ledgers}). Bold marks best SR.}
\label{tab:e3b}
\vspace{1pt}
\scriptsize
\setlength{\tabcolsep}{2.4pt}
\renewcommand{\arraystretch}{1.05}
\begin{tabular}{@{}l rrr rrr rrr rrr@{}}
\toprule
 & \multicolumn{3}{c}{\textbf{PushT TS} ($T{=}5$, $n{=}30$)} & \multicolumn{3}{c}{\textbf{Wall DINO} ($T{=}5$, $n{=}30$)} & \multicolumn{3}{c}{\textbf{Wall TS} ($T{=}5$, $n{=}30$)} & \multicolumn{3}{c}{\textbf{Wall TS} ($T{=}10$, $n{=}25$)} \\
\cmidrule(lr){2-4}\cmidrule(lr){5-7}\cmidrule(lr){8-10}\cmidrule(lr){11-13}
Planner & SR\% & s & GiB & SR\% & s & GiB & SR\% & s & GiB & SR\% & s & GiB \\
\midrule
Coarse(32)          & 0.0  & 16.5   & 1.91 & 13.3 & 7.3    & 0.65 & 10.0 & 16.5   & 1.91 & 4.0  & 32.7   & 1.92 \\
Ray-GN ($M{=}0$) & \textbf{90.0} & 145.6 & 2.28 & 3.3  & 40.1   & 0.49 & 33.3 & 86.5   & 1.22 & 24.0 & 289.4  & 2.29 \\
Coarse32$\to$Ray-GN & 83.3 & 161.4  & 2.28 & 43.3 & 44.4   & 0.65 & 56.7 & 102.9  & 1.91 & 20.0 & 302.9  & 2.29 \\
CEM-matched         & 46.7 & 161.8  & 3.02 & 86.7 & 43.7   & 0.65 & \textbf{70.0} & 102.1 & 1.96 & 40.0 & 302.1  & 2.88 \\
CEM-high ($2{,}000$r) & 86.7 & 998.1 & 3.56 & \textbf{90.0} & 430.8 & 1.04 & 60.0$^\dagger$ & 997.9 & 3.55 & \textbf{88.0} & 1974.0 & 3.58 \\
SS-Grad (\texttt{fp32}) & 86.7 & 879.6 & 7.66 & 30.0 & 338.4  & 1.75 & 66.7 & 879.9  & 7.66 & 52.0 & 1743.1 & 6.43 \\
PALM (reimpl.)      & \textbf{90.0} & 1783.7 & 7.66 & 26.7 & 2819.4 & 7.36 & 60.0 & 1014.5 & 7.65 & 36.0$^\ddagger$ & 2567.3 & 10.72 \\
\bottomrule
\end{tabular}
\vspace{1pt}
\begin{flushleft}
\scriptsize
$^\dagger$91.7\% of CEM-high failures on Wall TS $T{=}5$ exploit surrogate cost. $^\ddagger$PALM peaks at $44.0\%$ ($k{=}100$) before $75\%$ exploitation by $k{=}300$, where all episodes hit its tolerance-floor stop.
\end{flushleft}
\vspace{-8pt}
\end{table}

\paragraph{Single-basin manipulation versus multi-basin barriers.}
End-to-end \texttt{fp32} planning separates the two task geometries cleanly (Figure~\ref{fig:e3b_frontier}, Table~\ref{tab:e3b}). On single-basin straightened PushT, pure Ray-GN ties PALM at $90\%$ while running $5.1\times$ faster than PALM's early $90\%$ checkpoint ($k{=}100$) and $12.3\times$ faster than $k{=}400$ at a third of the memory, beating CEM-matched by over 40 points. On multi-basin Wall crossings, single-start Ray-GN stalls behind the partition. On DINO-WM, CEM-matched dominates ($86.7\%$ vs.\ Coarse32$\to$Ray-GN's $43.3\%$) at matched time and VRAM, while Coarse32$\to$Ray-GN runs over $60\times$ faster than unconverged PALM. On short TS-dim8 crossings, Coarse32$\to$Ray-GN is comparable to PALM in $10\times$ less time while CEM-high exploits the surrogate; on long 20D crossings, CEM-high ($88\%$) and SS-Grad ($52\%$) clearly outperform local refinement and PALM.

\paragraph{Corroboration across scale and training regularizers.}
Three supporting studies in Appendix~\ref{app:corroboration} connect these diagnostics to scale and training. Across eight RoboJEPA Reach sizes ($22\text{M}$--$8\text{B}$) on A100 GPUs, memory-bandwidth saturation erodes CEM's batching advantage and flips warm latency to Ray-GN at $2\text{B}$--$8\text{B}$ ($1.4$--$1.8\times$ faster; higher reward at $2\text{B}$, inconclusive at $4\text{B}/8\text{B}$). On a five-stage Wall sweep at fixed history, stronger temporal straightening lifts single-start GN-1x monotonically while iCEM stays flat. Finally, adding one-step inverse dynamics to collapsed LeWM PushT~\citep{strohm2026slim} restores local perturbation alignment and doubles Ray-GN success across all three seeds despite slightly higher five-step MSE.

\section{Discussion and Conclusion}\label{sec:conclusion}

\paragraph{What makes a world model useful for optimization.}
The kind of predictive accuracy a planner needs depends on how it interrogates the world model. Ray-GN acts both as a practical forward-only solver and as a probe of that dependence, while our hardware survey shows why the question matters at scale. Across our benchmarks, forward-only local refinement matches or outperforms broad sampling and multiple shooting when local perturbations are smooth, the encoded cost aligns with physical progress, and the task lies in one basin or receives coarse seeding at moderate action dimension. Conversely, rough local predictions, misaligned encoders, non-contact plateaus, and multi-basin barriers cause our tested local planners to fail---indicating that overcoming them requires broader search, coarse seeding, or changes to representation, parameterization, or initialization rather than lower rollout error alone.

\paragraph{Limitations and open problems.}
Our controlled interventions establish that local fidelity \emph{causally affects} relative planner performance, not yet a calibrated out-of-sample predictor on unfamiliar learned models. All experiments run in simulation using our \texttt{fp32} PALM reimplementation; our PushT sweep draws one independent Fourier field per episode and frequency (40 fields per condition), leaving within-episode repeated draws and a same-code contracting-only control (Appendix~\ref{app:e4}) as robustness checks. Finally, finite-difference probes scale linearly in action dimension, and ObjectPush leaves jointly smooth action geometry and task-aligned visual objectives open for world-model pretraining.

\clearpage
\bibliographystyle{iclr2027_conference}
\bibliography{references}

\clearpage
\appendix
\renewcommand{\thefigure}{A\arabic{figure}}
\setcounter{figure}{0}

\section{Fairness Factorial and Ray-Sweep Causal Isolation on 3D RoboJEPA}\label{app:e4}

To separate algorithmic gains from action-space radius, visual patch weighting, and damping-schedule design, we run two controlled closed-loop studies ($H{=}1$, $18$ MPC steps, \texttt{fp16} autocast) on RoboJEPA 300M across $n{=}20$ canonical setups per arm ($280$ episodes total; distinct from \S\ref{sec:e1}'s $H{=}5$ open-loop audit and matching Appendix~\ref{app:corroboration}'s scaling regime). All Ray-GN arms use strict zero random search ($M{=}0$), and CEM-128 returns the strictly best evaluated candidate rather than the elite mean, with initial sampling standard deviation scaled proportionally to the action radius $\rho$. All continuous comparisons use exact two-sided Wilcoxon signed-rank $p$-values; binary comparisons use exact two-sided McNemar tests.

\begin{figure}[htb]
  \centering
  \includegraphics[width=0.98\textwidth]{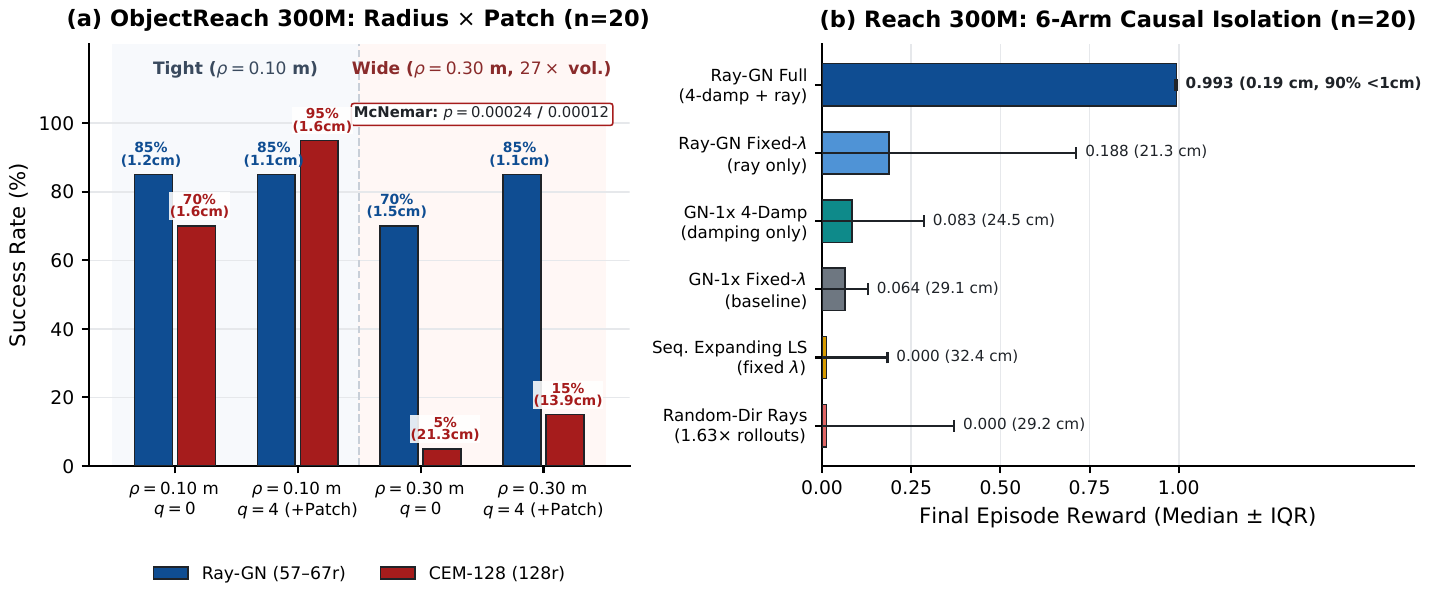}
  \vspace{-1.0em}
  \caption{\textbf{3D RoboJEPA 300M ($H{=}1$ closed-loop, $n{=}20$/arm) fairness and causal isolation.}
  \textbf{(a)} Matched $2{\times}2$ Radius ($\rho{\in}\{0.10,0.30\}$\,m) $\times$ Patch weighting ($q{\in}\{0,4\}$) factorial on ObjectReach: Ray-GN stays insensitive to the $27\times$ wider 3D search volume at $\rho{=}0.30$\,m ($70\%$--$85\%$ vs.\ $5\%$--$15\%$, McNemar $p{\le}0.00024$), while shrinking the action ball to $\rho{=}0.10$\,m lets CEM-128 reach comparable binary SR at $q{=}4$ ($95\%$ vs.\ $85\%$, $p{=}0.625$ n.s.) using $2.1\times$ more rollouts.
  \textbf{(b)} Six-arm causal isolation on Reach ($\rho{=}0.10$\,m box): neither 4-damping alone ($0\%$ $<2$\,cm) nor random-direction rays at $1.63\times$ rollouts ($0\%$) succeeds; expanding rays alone recover $25\%$, and combining 4-damping with parallel expanding rays achieves $1.9$\,mm median error ($90\%$ $<1$\,cm, $60\%$ strict $2$\,mm SR).}
  \label{fig:e4_app}
  \vspace{-0.4em}
\end{figure}

\paragraph{ObjectReach $2{\times}2$ Radius $\times$ Patch fairness factorial (Figure~\ref{fig:e4_app}a; $160$ episodes).}
At the wide default radius $\rho{=}0.30$\,m ($27\times$ larger 3D action-ball volume), Ray-GN outperforms CEM-128 under \emph{both} unpatched cost ($q{=}0$: $70.0\%$ vs.\ $5.0\%$ SR, $13{-}0$, McNemar $p{=}0.00024$; median distance $1.49$ vs.\ $21.25$\,cm, Wilcoxon $p{=}0.00005$; $63.0$ vs.\ $128$ rollouts/step) and patch-weighted cost ($q{=}4$: $85.0\%$ vs.\ $15.0\%$, $14{-}0$, $p{=}0.00012$; $1.05$ vs.\ $13.88$\,cm, $p{=}0.00169$; $67.0$ vs.\ $128$r; $1/20$ object-fall incident for Ray-GN vs.\ $0/20$ in all other cells). This indicates that wide-radius gains stem from insensitivity to action-ball volume rather than patch weighting or elite-mean bias. Conversely, shrinking the search ball to $\rho{=}0.10$\,m substantially aids sampling: at $q{=}0$, Ray-GN still leads in continuous precision ($85.0\%$ vs.\ $70.0\%$, McNemar $p{=}0.375$; median $1.17$ vs.\ $1.64$\,cm, Wilcoxon $p{=}0.0245$; reward $p{=}0.0289$; $57.4$ vs.\ $128$r), whereas at $q{=}4$, CEM-128 catches up on binary SR ($95.0\%$ vs.\ $85.0\%$, $1{-}3$, $p{=}0.625$ n.s.) while Ray-GN retains tighter median error ($1.05$ vs.\ $1.55$\,cm, $p{=}0.0826$ n.s.) at $2.1\times$ fewer rollouts ($61.3$ vs.\ $128$) and $1.45\times$ faster step time ($4.19$ vs.\ $6.09$\,s).

\paragraph{Reach six-arm causal isolation (Figure~\ref{fig:e4_app}b; $120$ episodes).}
To isolate whether Ray-GN's gains come from FD-GN directions, expanding ray scales, or multi-damping adaptation, we evaluate a strict same-code $2{\times}2$ factorial (all four arms calling identical box-constrained $L_1$-IRLS Gauss--Newton code) alongside two external controls:
(i) \emph{GN-1x Fixed-$\lambda$} ($\alpha{=}1$, fixed $\lambda$: $0.0\%$ strict $2$\,mm SR, $0/20$ $<2$\,cm, median $29.09$\,cm, reward $0.064$, $35.6$r);
(ii) \emph{GN-1x 4-Damp} ($\alpha{=}1$, $\mathcal{M}{=}\{0.25,1,4,16\}$: $0.0\%$, $0/20$ $<2$\,cm, $24.46$\,cm, reward $0.083$, $39.4$r);
(iii) \emph{Ray-GN Fixed-$\lambda$} (expanding rays $\mathcal{A}{=}\{0.25,\dots,16\}$, fixed $\lambda$: $25.0\%$, $5/20$ $<2$\,cm, $21.27$\,cm, reward $0.188$, $45.4$r; beats GN-1x Fixed-$\lambda$ on distance, Wilcoxon $p{=}0.0328$);
(iv) \emph{Ray-GN Full} (4-damping plus parallel expanding rays: $60.0\%$ strict $2$\,mm SR, $18/20{=}90\%$ $<1$\,cm, $19/20{=}95\%$ $<2$\,cm, median $0.19$\,cm [IQR $0.16$--$0.36$\,cm], reward $0.993$, $48.4$r; beats Ray-GN Fixed-$\lambda$ with Wilcoxon $p{=}0.00026$, McNemar $9{-}2$, $p{=}0.0654$, and beats both GN-1x arms with $12{-}0$, McNemar $p{=}0.00049$, Wilcoxon $p{=}1.9{\times}10^{-6}$);
(v) \emph{Random-Dir Rays} (same parallel ray structure along random unit directions at $1.63\times$ higher rollout budget, $79.0$r: $0.0\%$, $0/20$ $<2$\,cm, $29.17$\,cm, reward $0.000$, confirming FD-GN directions carry essential signal; vs.\ Full $p{=}1.9{\times}10^{-6}$); and
(vi) \emph{Seq.\ Expanding LS} (greedy sequential $\alpha{\in}\{1,2,4,8,16\}$ at fixed $\lambda$: $5.0\%$, $1/20$ $<2$\,cm, $32.35$\,cm, reward $0.000$, $21.3$r; vs.\ Full $11{-}0$, $p{=}0.00098$, Wilcoxon $p{=}3.8{\times}10^{-6}$). Because our sequential line-search control differs from Ray-GN Fixed-$\lambda$ both by stopping greedily along $\alpha$ and by omitting stencil-fallback and cached-Jacobian $\lambda$-retries, our causal isolation rests on the exact same-code $2{\times}2$ factorial and random-direction control, which show that informative FD-GN directions, expanding rays, and adaptive multi-damping together produce the observed precision (adding a same-code contracting-only $\alpha{\le}1$ multi-ray arm to separate expanding rays directly against \citet{dai2026lrti} remains future work).

\section{Additional Experimental Ledgers and Implementation Details}\label{app:ledgers}

\begin{table}[htb]
\centering
\caption{\textbf{Full 24-cell RoboJEPA 300M ($H{=}5$ open-loop, $n{=}8$/task) oracle-ladder ledger (\S\ref{sec:e1}).} Median distance $d_{\mathrm{med}}$ [IQR], mean distance $d_{\mathrm{mean}}$, median reward $r_{\mathrm{med}}$, mean rollouts/replan, and object displacement $>5$\,mm rate (\texttt{Ct\%}, ObjectPush) or zero-FD probe fraction.}
\label{tab:e1b_full}
\vspace{1pt}
\scriptsize
\setlength{\tabcolsep}{2.8pt}
\renewcommand{\arraystretch}{1.04}
\begin{tabular}{@{}ll rrrrc rrrrc@{}}
\toprule
 & & \multicolumn{5}{c}{\textbf{ObstacleReach ($n{=}8$)}} & \multicolumn{5}{c}{\textbf{ObjectPush ($n{=}8$)}} \\
\cmidrule(lr){3-7}\cmidrule(lr){8-12}
Rung & Planner & $d_{\mathrm{med}}$ [IQR] (m) & $d_{\mathrm{mean}}$ & $r_{\mathrm{med}}$ & Roll & zFD\% & $d_{\mathrm{med}}$ [IQR] (m) & $d_{\mathrm{mean}}$ & $r_{\mathrm{med}}$ & Roll & Ct\% \\
\midrule
\multirow{4}{*}{R1: RoboJEPA}
 & Ray-GN          & 0.484 [0.44,0.55] & 0.469 & 0.000 & 48.0 & 0.0 & 0.125 [0.12,0.13] & 0.125 & 0.002 & 41.1 & 0.0 \\
 & Coarse(32)      & 0.345 [0.30,0.36] & 0.328 & 0.295 & 32.0 & --- & 0.125 [0.12,0.13] & 0.125 & 0.002 & 32.0 & 0.0 \\
 & Coarse32$\to$Ray & 0.301 [0.27,0.35] & 0.294 & 0.364 & 79.5 & 0.0 & 0.125 [0.12,0.13] & 0.125 & 0.002 & 72.8 & 0.0 \\
 & CEM-matched     & 0.351 [0.26,0.38] & 0.319 & 0.286 & 78.0 & --- & 0.125 [0.12,0.13] & 0.125 & 0.002 & 78.0 & 0.0 \\
\midrule
\multirow{4}{*}{R2: Orac+ViT-G}
 & Ray-GN          & 0.479 [0.46,0.50] & 0.484 & 0.000 & 42.2 & 0.0 & 0.125 [0.12,0.13] & 0.125 & 0.002 & 21.2 & 0.0 \\
 & Coarse(32)      & 0.390 [0.25,0.49] & 0.366 & 0.174 & 32.0 & --- & 0.125 [0.12,0.13] & 0.125 & 0.002 & 32.0 & 0.0 \\
 & Coarse32$\to$Ray & 0.400 [0.31,0.49] & 0.380 & 0.138 & 78.1 & 8.8 & 0.125 [0.12,0.13] & 0.125 & 0.002 & 58.2 & 0.0 \\
 & CEM-matched     & 0.222 [0.21,0.26] & 0.254 & 0.514 & 78.0 & --- & 0.125 [0.12,0.13] & 0.125 & 0.002 & 78.0 & 0.0 \\
\midrule
\multirow{4}{*}{R3: Orac+Phys}
 & Ray-GN          & 0.144 [0.08,0.18] & 0.133 & 0.686 & 45.1 & 0.0 & 0.124 [0.12,0.13] & 0.124 & 0.011 & 39.0 & 0.0 \\
 & Coarse(32)      & 0.245 [0.20,0.30] & 0.247 & 0.466 & 32.0 & --- & 0.107 [0.07,0.13] & 0.101 & 0.089 & 32.0 & 75.0 \\
 & Coarse32$\to$Ray & 0.220 [0.16,0.24] & 0.213 & 0.541 & 76.5 & 33.8 & 0.058 [0.05,0.09] & 0.065 & 0.532 & 76.2 & 75.0 \\
 & CEM-matched     & 0.130 [0.11,0.18] & 0.149 & 0.718 & 78.0 & --- & 0.072 [0.06,0.09] & 0.074 & 0.443 & 78.0 & 87.5 \\
\bottomrule
\end{tabular}
\vspace{-4pt}
\end{table}

\paragraph{3D RoboJEPA replay metrics, margin decomposition, and paired ladder tests (\S\ref{sec:e1}).}
Across $n{=}10$ setups per task ($1{,}440$ replays; zero repeat-action drift, $0.000$\,m), \emph{ObstacleReach} yields broad Spearman $\rho(J_{\mathrm{pred}},J_{\mathrm{real}}){=}0.499$, $\rho(J_{\mathrm{real}},d_{\mathrm{phys}}){=}0.566$, local FD $\rho{=}0.225$, $\cos{=}0.239$, and $56.7\%$ $L_1$ encoder reversals; the $L_2$ margin decomposition (Proposition~\ref{prop:autopsy}; $300/300{=}100\%$ resolved probes, $43.6\%$ $L_2$ reversals) gives median $g{=}4.79\times$, $M_{\mathrm{pred}}{=}{+}0.030$, direction $h{-}m{=}{-}0.048$, gain $\tfrac{1-g}{2}x{=}{-}0.226$, anchor $j{=}{+}0.233$, and $M_{\mathrm{real}}{=}{-}0.005$, with predictor error accounting for $0.085$\,m of the $0.088$\,m median bank Top-1 regret ($97\%$ ratio of medians; encoder $0.003$\,m). \emph{ObjectPush} has $d_{\mathrm{eef,init}}{=}0.000$\,m on $10/10$ setups, $\rho(J_{\mathrm{pred}},J_{\mathrm{real}}){=}{+}0.866/{+}0.868$ on local/route strata, $\rho(J_{\mathrm{pred}},d_{\mathrm{phys}}){=}{-}0.660/{-}0.611$, and $100\%$ of median bank Top-1 regret ($0.051$\,m) from encoder distortion; scoring the 72 realized outcomes with the frozen encoder selects the zero-command plan (\texttt{idx\_E=54}) on all $10/10$ setups despite candidates reducing object distance by a median $5.12$\,cm. On the $H{=}5$ ladder ($n{=}8$/task, Table~\ref{tab:e1b_full}; ObjectPush interaction defined as object displacement $>5$\,mm), exact paired Wilcoxon / sign-flip tests give: ObstacleReach R1 Coarse32$\to$Ray-GN vs.\ Ray-GN $p{=}0.0156$; R3 Ray-GN ($8/8$ improved from R1/R2, $p{=}0.0078$) vs.\ CEM-matched direct $p{=}0.672$ (inconclusive at $n{=}8$), while mean (Ray$-$CEM) distance gap narrows from $+0.150$\,m (R1) and $+0.230$\,m (R2) to $-0.016$\,m (R3; R1$\to$R3 DiD $p{=}0.0391$, R2$\to$R3 DiD $p{=}0.0078$); ObjectPush R3 pure Ray-GN displaces the object $>5$\,mm on $0/8$ episodes, Coarse(32) on $6/8$, and Coarse32$\to$Ray-GN improves final distance on all $6/6$ of those episodes, beating Coarse(32) and Ray-GN on reward ($p{=}0.0156$) and distance ($p{=}0.0313$) while remaining comparable to CEM-matched ($p{=}0.547$ n.s.).

\paragraph{PushT Fourier perturbation, hyperparameters, rollout budgets, and stratum breakdown (\S\ref{sec:e2}).}
Each episode and frequency receives an independent deterministic Fourier bias field (40 distinct fields per condition, seeded by episode index and $\omega$), $b_{\mathrm{raw}}(u){=}\sqrt{2/M_F}\,W\cos(\Omega u{+}\phi)$ with $M_F{=}128$ features, $\Omega_{kj}{\sim}\mathcal{N}(0,\omega^2/D_u)$, $\phi_k{\sim}\mathrm{Unif}[0,2\pi)$, and $W_{dk}{\sim}\mathcal{N}(0,1/D_z)$, mean-centered and rescaled on an independent action bank to target RMS ($\sigma_{\mathrm{low}}{=}0.25$, $\sigma_{\mathrm{high}}{=}0.55$; $\omega_{\mathrm{smooth}}{=}0.7$, $\omega_{\mathrm{rough}}{=}16.0$). Algorithm~\ref{alg:raygn} uses FD radius $s{=}0.12$, $K{=}6$ iterations, $\mathcal{A}{=}\{0.25,1,2,4,8,16\}$, $\mathcal{M}{=}\{0.25,1,4\}$, $\lambda_{\min}{=}\max(10^{-8}e_{\max},10^{-10})$, $\lambda_{\max}{=}\max(10^6 e_{\max},10^6)$, and step deduplication tolerance $10^{-4}$; repeat-action drift is $0.000$\,px. Early stopping leaves Coarse16$\to$Ray-GN $2.0$--$13.6\%$ below CEM-matched's fixed $192$ rollouts ($165.8$--$188.1$ vs.\ $192$; $177$ on $D_{\mathrm{full}}$; $107.6$ on block-only exact physics). All DiD contrasts use two-sided paired sign-flip permutation tests and binary shifts use exact two-sided McNemar tests ($n{=}40$ stratified PushT episodes: $20$ active, $20$ stationary; $10\text{D}$ block-constant actions; strict \texttt{proposal\_n=0}, \texttt{top\_m=1} for pure-local solvers). At high RMS (mean $\sigma{=}0.555$ smooth vs.\ $0.563$ rough; $\rho_G{=}0.972{\to}0.982$, Kendall $\tau{=}0.885{\to}0.914$, $\cos_L{:}0.836{\to}0.203$, encoder reversals $4.5\%{\to}21.8\%$, median Jacobian ratio $0.41{\to}4.60$), Ray-GN drops $-22.5$\,pp in both block SR ($65.0\%{\to}42.5\%$, $p{=}0.0117$) and full SR ($32.5\%{\to}10.0\%$, $p{=}0.0117$), while CEM-high ($1{,}024$r) shifts $72.5\%{\to}82.5\%$ block ($p{=}0.219$) and $37.5\%{\to}42.5\%$ full ($p{=}0.688$). Active-20 vs.\ stationary-20 block SR shifts are: Ray-GN $40.0\%{\to}10.0\%$ active ($90.0\%{\to}75.0\%$ stationary), GN-1x $25.0\%{\to}0.0\%$ ($90.0\%{\to}90.0\%$), Coarse16$\to$Ray-GN $25.0\%{\to}10.0\%$ ($95.0\%{\to}70.0\%$), CEM-matched $35.0\%{\to}50.0\%$ ($95.0\%{\to}95.0\%$), and CEM-high $60.0\%{\to}70.0\%$ ($85.0\%{\to}95.0\%$). Paired (CEM-high $-$ local) interactions across all 40 episodes are: Ray-GN $+32.5$\,pp block SR (95\% bootstrap CI $[+17.5,+50.0]$\,pp, $p{=}0.0010$; $+40.0$\,pp active), $+27.5$\,pp full SR ($[+10.0,+45.0]$\,pp, $p{=}0.0114$), and $+11.30$\,px block error ($[+5.64,+17.37]$\,px, $p{=}0.0005$; defined as $(d_{\mathrm{Ray}}{-}d_{\mathrm{CEM}})_{\mathrm{rough}}-(d_{\mathrm{Ray}}{-}d_{\mathrm{CEM}})_{\mathrm{smooth}}$); GN-1x $+22.5$\,pp block SR ($p{=}0.0117$); Coarse16$\to$Ray-GN $+30.0$\,pp block SR ($p{=}0.0065$). At low RMS (mean $\sigma{=}0.252$ smooth vs.\ $0.256$ rough; $\rho_G{=}0.992/0.993$), roughness flips Coarse16$\to$Ray-GN from beating CEM-matched ($50.0\%$ vs.\ $35.0\%$ full SR) to losing ($20.0\%$ vs.\ $40.0\%$; DiD $+35.0$\,pp vs.\ CEM-matched, $p{=}0.0009$; $+27.5$\,pp vs.\ CEM-high, $p{=}0.0034$), while pure Ray-GN shows a directional $+15.0$\,pp block DiD ($p{=}0.109$ n.s.). On $F_t$ interpolation, $t{=}0{\to}0.25$ McNemar tests give $p{=}0.0075$ (Coarse16$\to$Ray-GN) and $p{=}0.0391$ (CEM-high), with zero-FD steps falling $8.8\%{\to}0\%$; on block-only exact physics, active/all-40 mean errors are $56.8/31.8$\,px (Ray-GN), $20.1/13.3$\,px (Coarse16$\to$Ray-GN), and $6.1/5.6$\,px (CEM-high). The high-RMS split replicates in $20\text{D}$ linear-ramp actions ($n{=}16$: Ray-GN $68.8\%{\to}50.0\%$ block SR; CEM-high $62.5\%{\to}75.0\%$).

\paragraph{Hardware VRAM, PALM reimplementation parity, exploitation metric, and stopping (\S\ref{sec:e3}).}
In Figure~\ref{fig:e3a_hw}a ($B{=}50$, \texttt{fp32}), checkpointed/$T$-serialized PALM takes $37.5$\,GiB on TS-dim8 and $20.3$\,GiB ($108.6$\,s/step) on RoboJEPA 1B (SS-Grad $16.3$\,GiB, $142.2$\,s/step), while serial Ray-GN uses $3.55$, $1.02$, $10.26$, and $8.54$\,GiB across TS-dim8, DINO-WM, 300M, and 1B (at $B{=}1$ on 1B \texttt{repeat=1}, PALM uses $6.20$\,GiB vs.\ Ray-GN's $8.01$\,GiB). At fixed $T{=}5$ ($D_u{\in}\{10,20,50\}$, Figure~\ref{fig:e3a_hw}b), Ray-GN scales $4.06\times$ (TS-dim8) and $4.03\times$ (DINO-WM) while AD and CEM stay within $\pm 0.2\%$. We follow Algorithm~1 of \citet{bounou2026palm} in \texttt{fp32} using AdamW on primal actions and latent defect slacks with augmented Lagrangian penalty schedule $\rho$, native checkpoint history (\texttt{hist\_len=3} for TS-dim8, \texttt{hist\_len=1} for DINO-WM), verified crossings via \texttt{fix\_wall\_location}, and separated-proprioception state repacking whose rollout discrepancy against repacked forward rollouts is $\le 5.96{\times}10^{-7}$ on TS-dim8 and $\le 3.81{\times}10^{-6}$ on DINO-WM (raw-vs.-repacked single-step difference $0.009$--$0.068$ on TS-dim8 and $0.318$ on DINO-WM due to separate proprio normalization). We define \emph{surrogate exploitation} operationally as the fraction of physically failed episodes whose planned rollout goal loss $C_{\mathrm{pred}}(u)$ falls at or below the median $H$-step validation MSE of held-out ground-truth trajectories. PALM's \texttt{floor\_ii} stopping condition triggers when all per-step defect tolerances $(\tau_{v,t},\tau_{p,t})$ hit their calibration floor $(\tau_{\min,v},\tau_{\min,p})$ before maximum defect falls below $\tau_{\mathrm{conv}}$. On TS-dim8 Wall $T{=}10$, $100\%$ of episodes triggered \texttt{floor\_ii} by $k{=}300$ ($36.0\%$ final SR; peak $44.0\%$ at $k{=}100$ before surrogate exploitation reached $75\%$ of failures). On DINO-WM $75\text{kD}$ Wall $T{=}5$, $29/30$ episodes remained unconverged at $k{=}800$ across $301\text{kD}$ slack variables ($6.7\%{\to}13.3\%{\to}20.0\%{\to}26.7\%$ across $k{=}100,200,400,800$). On PushT TS-dim8, PALM reaches $90.0\%$ at $k{=}100$ ($742.6$\,s) and $k{=}400$ ($1{,}783.7$\,s). Subspace-matched PALM controls (\texttt{block\_const}, $D_u{=}10$) perform identically or slightly worse than full-space PALM ($D_u{=}50$): $60.0\%$ in $944.6$\,s (vs.\ $60.0\%$ in $1{,}014.5$\,s) on TS-dim8 Wall $T{=}5$, and $20.0\%$ in $2{,}849.6$\,s (vs.\ $26.7\%$ in $2{,}819.4$\,s) on DINO-WM Wall $T{=}5$.

\paragraph{Paired statistical tests for Table~\ref{tab:e3b}.}
Exact two-sided paired McNemar tests on PushT TS-dim8 ($n{=}30$): Ray-GN vs.\ CEM-matched $+13/{-}0$ ($p{=}0.00024$); Coarse32$\to$Ray-GN vs.\ CEM-matched $+11/{-}0$ ($p{=}0.00098$); Ray-GN vs.\ PALM $+2/{-}2$ ($p{=}1.00$). On DINO-WM Wall ($n{=}30$): Coarse32$\to$Ray-GN vs.\ Ray-GN $p{=}0.00183$; Coarse32$\to$Ray-GN vs.\ Coarse(32) $p{=}0.0117$; Coarse32$\to$Ray-GN vs.\ PALM $+9/{-}4$ ($p{=}0.267$ n.s.); CEM-matched vs.\ Coarse32$\to$Ray-GN $p{=}0.00098$. On TS-dim8 Wall $T{=}5$ ($n{=}30$): Coarse32$\to$Ray-GN vs.\ Coarse(32) $p{=}0.00131$; Coarse32$\to$Ray-GN vs.\ PALM $+4/{-}5$ ($p{=}1.00$); CEM-matched vs.\ Coarse32$\to$Ray-GN $p{=}0.388$ n.s. On TS-dim8 Wall $T{=}10$ ($n{=}25$): CEM-high vs.\ Ray-GN $p{=}0.00003$; CEM-high vs.\ CEM-matched $p{=}0.00049$.

\paragraph{Fixed-model $D_u$ sweep disclosure ($D_u{=}4, T{=}2$).}
Our sweep also timed a shorter-horizon configuration ($D_u{=}4, T{=}2$): TS-dim8 Ray-GN $42.8$\,ms/iter, PALM $106.0$\,ms/outer, SS-Grad $18.0$\,ms/step; DINO-WM Ray-GN $39.5$\,ms, PALM $61.8$\,ms, SS-Grad $17.8$\,ms. Because changing $T{=}2{\to}5$ independently alters horizon depth for all planners, Figure~\ref{fig:e3a_hw}b restricts strictly to fixed $T{=}5$ ($D_u{\in}\{10,20,50\}$).

\section{Derivations of Step-Length Scaling and Signed Margin Decomposition}\label{app:proofs}

\begin{proof}[Proof of Proposition~\ref{prop:foreshorten}]
In $W^{1/2}$-whitened coordinates ($\|\cdot\|_W=\|\cdot\|_2$), let $\Delta F := F(u^*)-F(0)$ so $c_{\mathrm{ray}} = \|\Delta F\|_2 > 0$ and $z_g - F(0) = \Delta F + r_\perp$ with $r_\perp \perp \mathcal{T}_0 := \operatorname{col}(J_0)$.
Since $J_0\in\mathbb{R}^{D_z\times D_u}$ has full column rank, $G_0 = J_0^\top J_0 \succ 0$ is invertible, $J_0^\dagger = G_0^{-1}J_0^\top$, and $P_{\mathcal{T}_0} := J_0 J_0^\dagger$ is the orthogonal projector onto $\mathcal{T}_0$.
Because $r_\perp \perp \mathcal{T}_0$, $P_{\mathcal{T}_0} r_\perp = 0$ and therefore $J_0 d_{\mathrm{GN}} = J_0 J_0^\dagger(\Delta F + r_\perp) = P_{\mathcal{T}_0}\Delta F$.
Taking norms gives
\begin{align*}
  \|d_{\mathrm{GN}}\|_{G_0}
  &= \sqrt{d_{\mathrm{GN}}^\top J_0^\top J_0 d_{\mathrm{GN}}}
   = \|J_0 d_{\mathrm{GN}}\|_2
   = \|P_{\mathcal{T}_0}\Delta F\|_2 \\
  &= \|\Delta F\|_2 \cos\angle(\Delta F,\mathcal{T}_0)
   = c_{\mathrm{ray}}\cos\psi_{\mathcal{T}_0}.
\end{align*}
Dividing by $\|u^*\|_{G_0} = \|J_0 u^*\|_2 = v_0 > 0$ yields the middle equality of~\eqref{eq:foreshorten}. Because $F$ is piecewise-$C^1$ along $[0,u^*]$, the arc length $\bar{v}_{\mathrm{act}}=\int_0^1\|\gamma'_{\mathrm{act}}(t)\|_2\,dt\ge c_{\mathrm{ray}}>0$ is finite and well-defined; substituting $c_{\mathrm{ray}} = \bar{v}_{\mathrm{act}}/\tau_{\mathrm{act}}$ gives the rightmost factorization.
\end{proof}

\begin{proof}[Proof of Proposition~\ref{prop:autopsy}]
Write $r := F(u)-z_g$, $b := F(u)-F_{\mathrm{true}}(u)$, $p := F(u+\delta u)-F(u)$, and $q := F_{\mathrm{true}}(u+\delta u)-F_{\mathrm{true}}(u)$, so $r_{\mathrm{true}} := F_{\mathrm{true}}(u)-z_g = r - b$, $F(u+\delta u)-z_g = r + p$, and $F_{\mathrm{true}}(u+\delta u)-z_g = r - b + q$.
Expanding both squared $W$-norms directly (with zero linearization remainder):
\begin{align*}
  \Delta C_{\mathrm{pred}}
  &= \|r + p\|_W^2 - \|r\|_W^2
   = 2\langle p, r\rangle_W + \|p\|_W^2
   = -2\|p\|_W R\, m + \|p\|_W^2, \\
  \Delta C_{\mathrm{real}}
  &= \|r - b + q\|_W^2 - \|r - b\|_W^2
   = 2\langle q, r - b\rangle_W + \|q\|_W^2
   = -2\|q\|_W R\,(h + j) + \|q\|_W^2,
\end{align*}
using $\langle p, -r\rangle_W = \|p\|_W R\,m$, $\langle q, -r\rangle_W = \|q\|_W R\,h$, and $\langle q, b\rangle_W = \|q\|_W R\,j$ for $R = \|r\|_W > 0$ and $p,q\neq 0$.
Dividing by $R^2$ and substituting $x = \|p\|_W/R > 0$ and $\|q\|_W/R = g x > 0$ yields
\[
  \frac{\Delta C_{\mathrm{pred}}}{R^2} = -2xm + x^2 = -2x M_{\mathrm{pred}}, \qquad
  \frac{\Delta C_{\mathrm{real}}}{R^2} = -2gx(h + j) + g^2 x^2 = -2gx M_{\mathrm{real}}.
\]
Rewriting $M_{\mathrm{real}} = h + j - \tfrac{gx}{2} = (m - \tfrac{x}{2}) + (h - m) + \tfrac{1-g}{2}\,x + j$ gives the additive split in~\eqref{eq:autopsy}.
Since $R,x,g>0$ whenever $p,q\neq 0$, $\Delta C_{\mathrm{pred}} < 0 \iff M_{\mathrm{pred}} > 0$ and $\Delta C_{\mathrm{real}} > 0 \iff M_{\mathrm{real}} < 0$, establishing the equivalence.
\end{proof}

\paragraph{Remark on smooth versus rough error fields.}
For a zero-mean stationary smooth field $b(u) = \sigma\,\xi(u/\ell)$ with RMS $\sigma$ and correlation length $\ell$ ($\mathbb{E}[\|\xi\|^2]=1$, $\mathbb{E}[\|J_\xi\|^2]=O(1)$), the perturbation error $e = b(u+\delta u)-b(u)$ has RMS $(\mathbb{E}[\|e\|^2])^{1/2} = O(\sigma\|\delta u\|/\ell)$ when $\ell \gg \|\delta u\|$. Conversely, when $\ell \lesssim \|\delta u\|$ and the stencil endpoints have negligible cross-correlation ($\mathbb{E}[\langle b(u{+}\delta u), b(u)\rangle] \approx 0$), expanding $\mathbb{E}[\|b(u{+}\delta u)-b(u)\|^2]$ yields an RMS error of $(\mathbb{E}[\|e\|^2])^{1/2} \approx \sqrt{2}\,\sigma$ (noting that deterministic Fourier fields can still exhibit frequency-specific aliasing relative to the stencil radius). Hence two models can share nearly matched global RMS $\sigma$ and comparable global rank correlation while differing by an order of magnitude in finite-difference Jacobian error.

\section{Corroborating Studies on Real Trained World Models}\label{app:corroboration}

\paragraph{A100-40GB RoboJEPA scaling ($22\text{M}$--$8\text{B}$, $n{=}20$/scale).}
Across eight RoboJEPA Reach scales ($\rho{=}0.30$\,m, $5$ closed-loop steps, compiled \texttt{fp16}), CEM-128 ($128$ rollouts/step $\times 5{=}640$/ep) edges Ray-GN ($\approx 60$/step $\approx 300$/ep) in warm latency on small memory-bound models ($300\text{M}$: $10.8$\,s vs.\ $12.4$\,s, $18.4$ vs.\ $5.7$\,GB VRAM, reward $0.738$ vs.\ $0.980$, $p_{\mathrm{Holm}}{=}0.0023$; at $50\text{M}$, outlier stalled seeds pull Ray-GN's mean to $0.718$ vs.\ $0.796$, $p_{\mathrm{Holm}}{=}1.00$, median $0.949$). Once $40$\,GB memory walls collapse batching gain at $2\text{B}$--$8\text{B}$, Ray-GN crosses over to win warm latency by $1.42$--$1.76\times$ ($2\text{B}$: $21.5$ vs.\ $30.6$\,s, reward $0.944$ vs.\ $0.825$, $p_{\mathrm{Holm}}{=}0.0111$; $4\text{B}$: $30.8$ vs.\ $54.2$\,s, reward $0.865$ vs.\ $0.802$, $p_{\mathrm{Holm}}{=}0.228$ n.s.; $8\text{B}$: $66.0$ vs.\ $100.4$\,s, reward $0.891$ vs.\ $0.819$, $p_{\mathrm{Holm}}{=}0.080$ n.s.).

\paragraph{Temporal straightening and 1-step inverse dynamics.}
On a five-stage ceteris-paribus Wall sweep ($n{=}100$ disjoint test episodes), holding history $h{=}3$ fixed and increasing temporal straightening~\citep{wang2026ts} ($\lambda{:}0{\to}10^{-1}$, tortuosity $2.595{\to}2.185$) lifts single-start GN-1x monotonically ($53\%{\to}72\%$, $p{=}0.00088$) while iCEM stays flat ($91\%{\to}87\%$, $p{=}0.42$ n.s.). Separately, adapting a collapsed LeWM PushT checkpoint across three matched seeds ($s{\in}\{101,202,303\}$) with a 1-step inverse-dynamics loss (confirming \citet{strohm2026slim}) raises strong-mode perturbation cosine from $0.697{\pm}0.013$ to $0.863{\pm}0.004$ (mean $\pm$ SD, paired $t$-test across $n{=}3$ seeds $p{=}0.0011$), cuts strong-mode reversals $4.5\times$ ($19.7\%{\to}4.4\%$), and lifts Ray-GN success from $17.5\%$ to $35.0\%$ ($3/3$ seeds) despite slightly higher 5-step forward MSE ($7.23$ vs.\ $6.74$).

\end{document}